\documentclass[letterpaper]{article} 
\usepackage[preprint]{aaai2027}  
\usepackage[hyphens]{url}  
\usepackage{graphicx} 
\usepackage{natbib}  
\usepackage{caption} 
\usepackage{algorithm}
\usepackage{algorithmic}
\usepackage{array}
\usepackage{subcaption}
\usepackage{amsmath}
\usepackage{multirow}
\usepackage{comment}

\usepackage{newfloat}
\usepackage{listings}
\DeclareCaptionStyle{ruled}{labelfont=normalfont,labelsep=colon,strut=off} 
\floatstyle{ruled}
\newfloat{listing}{tb}{lst}{}
\floatname{listing}{Listing}

\usepackage{booktabs}

\title{Pruning Redundant Literals in Tsetlin Machines via Minimal Co-Firing Clauses}
\author{
    Kunal Dumbre\textsuperscript{\rm 1},
    Mayur Shende\textsuperscript{\rm 1},
    Ole-Christoffer Granmo\textsuperscript{\rm 1},
    Lei Jiao\textsuperscript{\rm 1}
}
\affiliations{
    \textsuperscript{\rm 1} University of Agder, Grimstad, Norway\\

}

\begin{document}

\maketitle

\begin{abstract}
Tsetlin Machines (TMs) represent learned decision rules as propositional clauses, providing interpretable models with efficient bitwise inference. However, TM feedback reinforces literals independently, causing clauses to accumulate redundant literals that increase model size without improving accuracy. Existing approaches either rely on context-specific independence estimation that requires more training epochs to achieve clause reduction or reduce clause size based on soft constraint  at the cost of accuracy. We propose Minimal Co-Activation Feedback (TM-MCAF), a lightweight feedback rule that uses the smallest correctly firing clauses for each training sample as a sample-local reference and encourages longer co-firing clauses to remove unnecessary literals while leaving disjoint clauses unchanged. Across 15 datasets spanning Bayesian network node classification, tabular, image, and text domains, TM-MCAF reduces average clause size by 27–95\% relative to standard TM and 15–95\% relative to Type III Feedback (TM3), converges to its final clause size within 10–20 epochs versus $100+$ for TM3 on image, and yields accuracy statistically indistinguishable from both baselines (Wilcoxon signed-rank, $p > 0.05$), with a small positive mean shift on $10/15$ datasets versus TM and $11/15$ versus TM3, while significantly reducing clause size across all $15$ datasets ($p = 6.1 \times 10^{-5}$).
\end{abstract}


\section{Introduction}
\label{sec:introduction}

Interpretability means understanding and explaining how an AI or machine learning model makes its decisions or predictions \cite{miller2019explanation}. It is very important in areas like healthcare, finance, law, and autonomous systems, where AI decisions can affect people's lives and safety \cite{https://doi.org/10.1002/widm.70075,XU2025102721}. Good interpretability builds trust, helps find errors, supports regulations, and improves accountability.

Existing approaches to interpretability can broadly be categorized as intrinsic versus post-hoc, model-specific versus model-agnostic, and global versus local \cite{molnar2020interpretable, https://doi.org/10.1002/widm.70075}. Intrinsically interpretable models, such as linear regression and decision trees, are easy to understand but often perform poorly on complex tasks \cite{kruschel2024challengingperformanceinterpretabilitytradeoffevaluation}. In contrast, powerful models like Random Forests, XGBoost, and deep neural networks provide higher accuracy but act as black boxes \cite{SHARMA20251200, kruschel2024challengingperformanceinterpretabilitytradeoffevaluation}. Their predictions are usually explained using post-hoc methods like LIME \cite{10.1145/2939672.2939778} and SHAP \cite{3295222.3295230}, which only approximate the model’s reasoning. This creates the well-known trade-off between accuracy and interpretability.

Tsetlin Machines (TMs) \cite{granmo2021tsetlinmachinegame} overcome the accuracy–interpretability trade-off by learning logical rules directly, making their decisions naturally interpretable \cite{9316190, 8798633}. However, this is useful only when the clauses are compact. In TMs, literals are added independently without checking if they are needed, making clauses unnecessarily large without improving accuracy. Ideally, each clause should include only the minimum required literals, but finding this exactly during training is computationally infeasible. Existing methods either enforce a fixed clause-length limit \cite{ijcai2023p378}, which can reduce accuracy, or use Type III feedback (TM3) \cite{granmo2023learningminimalistictsetlinmachine} to estimate literal independence, which produces smaller clauses but requires a substantially higher number of epochs to converge, increasing computational overhead and making it less suitable for resource-constrained and edge applications.

We observe that a simple sample-level signal for literal necessity is already available during training. If multiple clauses correctly fire for the same sample, the shortest clause is already sufficient for the prediction, making extra literals in the longer co-firing clauses redundant. Based on this, we propose Minimal Co-Activation Feedback (TM-MCAF), which uses the shortest correctly firing clauses as a reference and encourages longer clauses to remove unnecessary literals through the existing Type Ia/Ib feedback. 

Our contributions are as follows:
\begin{enumerate}
\item We introduce TM-MCAF, pruning redundant
clause literals via a signal already available during training, without introducing any new hyperparameters or Tsetlin automata (TA).
\item Across 15 datasets, TM-MCAF matches accuracy over TM
and TM3 while reducing clause size on every dataset and
converging faster.
\item We validate pruning using ground-truth Markov blankets (MB), showing that irrelevant literals are effectively removed.
\end{enumerate}

The rest of the paper is organized as follows. Section~\ref{sec:overview} introduces the TM. Section~\ref{sec:proposed_method} presents TM-MCAF, Section~\ref{sec:experiments} the experimental setup and results, and Section~\ref{sec:Conclusion} concludes the paper.

\section{Overview of the Tsetlin Machine} \label{sec:overview}
TMs are ensembles of TA that perform propositional-logic-based pattern recognition using efficient bitwise operations and game-theoretic learning, avoiding floating-point computation, with accuracy comparable to or better than attention-based neural networks \cite{Sharma_Yadav_Granmo_Jiao_2023}. TMs have been applied in sentiment analysis \cite{Yadav_Jiao_Granmo_Goodwin_2021}, robust interpretation \citep{ijcai2022p616}, image classification \citep{Jeeru_article}, contextual bandits \citep{NEURIPS2022_c2d550cf}, and federated learning \citep{qi2025fedtmos}. Their hardware-friendly, energy-efficient \citep{tunheim2025alldigital86njframe65nmtsetlin} design makes them ideal for IoT and edge computing, while convergence studies confirm reliable Boolean-operation learning after training \citep{9881240, 9445039}. The details of TM can be found in \citep{granmo2021tsetlinmachinegame} and we summarize briefly the operational concept below with algorithm~\ref{alg:wtm}.

\subsection{Tsetlin Machine Concept}
\label{sec:tm_concept}

For a Boolean input $\mathbf{x} = [x_1, \dots, x_o] \in \{0,1\}^o$, the TM forms
literals $L = \{x_1, \dots, x_o, \lnot x_1, \dots, \lnot x_o\}$, containing the features and their negations. Each literal is
linked to a TA with $2N$ states ($N$ Exclude and $N$ Include). The TA's current state decides whether to include the literal in the clause. 
A clause $C_i$ takes the logical AND of the included literal subset, outputting 1 iff all its literals are true. 
Each class is assigned $m$ clauses, split evenly into positive polarity ($C^+$, voting for the class) and negative ($C^-$, voting against the class) polarity. 
The total vote, $s(\mathbf{x})$ of the clauses for a given input is given by,

\begin{equation}
s(\mathbf{x}) = \sum_{i=1}^{m/2} C_i^+(\mathbf{x}) - \sum_{i=1}^{m/2} C_i^-(\mathbf{x})
\end{equation}

In the case of binary classification, the prediction is given by, $\hat{y} = u(s(\mathbf{x}))$, where $u(v) = 1$ if $v \geq 0$, else 0.
For multi-class problems, each class $k$ keeps its own clause set and its own class sum $s_k(\mathbf{x})$. The predicted class is the one with the highest vote.
\begin{equation}
\hat{y} = \arg\max_k \big( s_k(\mathbf{x}) \big)
\end{equation}

\subsection{Tsetlin Machine Learning}
\label{sec:tm_learning}
During training, the TM uses Type I (Ia and Ib) and Type II feedback to update each literal's TA, based on the class sum and the hyperparameters $S$ (specificity) and $T$ (threshold). Which feedback a clause receives depends on its polarity and the class label. Positive-polarity clauses ($C^+$) receive Type I feedback when $y=1$ and Type II feedback when $y=0$; negative-polarity clauses ($C^-$) receive the reverse, Type I when $y=0$ and Type II when $y=1$.

\textbf{Type Ia (Recognize) Feedback}: This feedback rewards correctly firing clauses, and reinforces the pattern a clause is matching, i.e. the active positive polarity clauses of the class with $y=1$, and active negative polarity clauses of the class with $y=0$. 
Feedback to each literal $l_k$ depends on its truth value in the input. If $l_k=1$, the TA state is incremented (moved towards maximal Include) with probability 1, thereby reinforcing the learned pattern. If $l_k=0$, the TA state is decremented (moved towards maximal Exclude) with probability $\frac{1}{S}$.

\textbf{Type Ib (Erase) Feedback}: This feedback is used to fix false negatives, and is given to inactive positive polarity clauses. It pushes all the literals in the clauses towards state 0 (maximal exclusion), with a probability $\frac{1}{S}$, effectively trying to erase the clause and so that it can capture a different pattern.

\textbf{Type II (Reject) Feedback}: This feedback suppresses false positives by trying to fix incorrectly firing clauses, i.e. active positive-polarity clauses of the class with $y=0$ and active negative-polarity clauses of the class with $y=1$.
If $l_k=0$, the Exclude action is penalized with probability 1, pushing the TA state towards the boundary until the literal is just included. 
This forces the inclusion of literals, that would turn the clause output to 0.

\subsubsection{Threshold-Based Activation / Ensemble Effect}
\label{sec:threshold_activation}

Feedback is applied only to a randomly chosen clause subset, controlled by
threshold $T$. First clamp the sum:
\begin{equation}
c(x) = \text{clamp}(s(\mathbf{x}), -T, T)
\end{equation}
Then each clause receives feedback with probability:
\begin{equation}
p_i(\mathbf{x}) =
\begin{cases}
\dfrac{T+c(\mathbf{x})}{2T}, & y=0 \\[4pt]
\dfrac{T-c(\mathbf{x})}{2T}, & y=1
\end{cases}
\end{equation}
As $s(\mathbf{x})$ approaches $\pm T$, the update probability $p_i(x)$ decreases, slowing down the feedback frequency and eventually stopping. 
The randomized clause selection preserves diversity across clauses covering different sub-patterns.

\begin{algorithm}[t]
\caption{Weighted Tsetlin Machine Training}
\label{alg:wtm}
\textbf{Input}: Training data $(\mathbf{x}, y)$, $m$, $T$, $S$\\
\textbf{Initialize}: Random initialization of TAs
\begin{algorithmic}[1]
\STATE \textbf{Begin:} $n$-th training round
\FOR{$i = 1, \dots, m$} 
\IF{$p_i = 1$} 
\IF{($y=1$ and $i$ is odd) or ($y=0$ and $i$ is even)}
\IF{$C_i = 1$}
\STATE $w_i \leftarrow w_i + 1$
\FOR{feature $k = 1, \dots, 2o$}
\IF{$l_k = 1$}
\STATE Type Ia Feedback
\ELSE
\STATE Type Ib Feedback
\ENDIF
\ENDFOR
\ELSE
\STATE $w_i \leftarrow w_i$
\STATE Type Ib Feedback
\ENDIF
\ELSE
\IF{$C_i = 1$}
\IF{$w_i > 0$}
\STATE $w_i \leftarrow w_i - 1$
\ENDIF
\FOR{feature $k = 1, \dots, 2o$}
\IF{$l_k = 0$}
\STATE Type II Feedback
\ELSE
\STATE Inaction
\ENDIF
\ENDFOR
\ELSE
\STATE $w_i \leftarrow w_i$
\STATE Inaction
\ENDIF
\ENDIF
\ENDIF
\ENDFOR
\end{algorithmic}
\end{algorithm}

\subsection{Weighted Tsetlin Machine}
The Weighted Tsetlin Machine, proposed by \citep{9316190}, builds upon the TM by associating a weight with each clause instead of replicating similar clauses to amplify their effect. This approach results in more compact models and provides finer control over the influence of individual clauses. Initially, all clause weights are set to 1 for positive polarity clauses and -1 for negative polarity clauses. During training, Type Ia feedback increases the weight of clauses that correctly predict the target class, whereas Type II feedback decreases the weight of clauses contributing to false positives. The final decision is made using a weighted majority vote over all clauses :

\begin{equation}
s(\mathbf{x}) = \sum_{i=1}^{m/2} w_i^+ C_i^+(\mathbf{x}) + \sum_{i=1}^{m/2} w_i^- C_i^-(\mathbf{x}).
\label{eq:weight_tm}
\end{equation}

\section{Proposed Method}
\label{sec:proposed_method}
We present our proposed method in two subsections: Reference Set, which describes how the reference set is constructed from firing clauses, and Feedback Rule, which describes how this reference set is used to guide Type I feedback and reduce clause size. We also provide the corresponding algorithm~\ref{alg:reference_set_feedback} and a complexity analysis of the proposed method.
\subsection{Reference Set Construction}
Let $X_t = (x_1, \dots, x_o) \in \{0,1\}^o$ be a training example with target
label $y_t$, and let $C_1, \dots, C_m$ denote the clauses of polarity matching
$y_t$. Each clause $C_j$ is defined by its set of included literals
$L_j \subseteq \{x_1, \dots, x_o, \lnot x_1, \dots, \lnot x_o\}$, and fires on
$X_t$, written $C_j(X_t) = 1$, iff every literal in $L_j$ evaluates to true.

Let
\begin{equation}
F_t = \{ C_j : C_j(X_t) = 1 \}
\end{equation}
denote the set of clauses that fire on $X_t$ and are therefore eligible for
Type~Ia feedback under the standard TM update rule. Among these, we identify
the clauses with the fewest included literals:

\begin{equation}
l^*_t = \min_{C_j \in F_t} |L_j|, \qquad
M_t = \{ C_j \in F_t : |L_j| = l^*_t \}.
\end{equation}

Rather than treating a single such minimal clause as the ground truth
explanation for the sample, we take the union of literals across all minimal
firing clauses as the reference set:
\begin{equation}
R_t = \bigcup_{C_j \in M_t} L_j.
\end{equation}

$R_t$ is recomputed independently for every training
sample and is never stored as clause state; it exists only to arbitrate feedback for the current update step.

\subsection{Feedback Rule}
For each firing clause $C_j \in F_t$, we compare its literal set $L_j$ against
the reference set $R_t$ by decomposing it into an overlap and an excess
component:
\begin{equation}
O_j = L_j \cap R_t, \qquad E_j = L_j \setminus R_t.
\end{equation}

Feedback is then assigned as follows:
\begin{equation}
\text{feedback}(C_j) =
\begin{cases}
\textbf{Type Ia} & \text{if } O_j = \emptyset \\
\textbf{Type Ia} & \text{if } O_j \neq \emptyset \text{ and } E_j = \emptyset \\
\textbf{Type Ib} & \text{if } O_j \neq \emptyset \text{ and } E_j \neq \emptyset
\end{cases}
\end{equation}

A clause is pruned (Type~Ib) only if it overlaps the reference set while containing redundant literals. Clauses fully contained in the reference set receive Type~Ia reinforcement, while clauses with no overlap recieve Type~Ia reinforcement since they may represent valid alternative sub-patterns. Clauses that do not fire on $X_t$ ($C_j \notin F_t$) are also unaffected and continue to receive standard TM feedback.

\begin{algorithm}[t]
\caption{Minimal Co-Activation Feedback}
\label{alg:reference_set_feedback}
\textbf{Input}: training sample $(X_t, y_t)$; clauses $\{C_1, \dots, C_m\}$ of polarity matching $y_t$; current literal-inclusion sets $\{L_1, \dots, L_m\}$\\
\textbf{Output}: feedback type in $\{\text{Ia}, \text{Ib}\}$ assigned to every firing clause
\begin{algorithmic}[1]
\STATE $F_t \leftarrow \{ C_j : C_j(X_t) = 1 \}$ \COMMENT{clauses that fire}
\IF{$F_t = \emptyset$}
    \STATE \textbf{return} \COMMENT{no Type I feedback this step}
\ENDIF
\STATE $l^* \leftarrow \min_{C_j \in F_t} |L_j|$
\STATE $M_t \leftarrow \{ C_j \in F_t : |L_j| = l^* \}$ \COMMENT{minimal firing clauses}
\STATE $R_t \leftarrow \bigcup_{C_j \in M_t} L_j$ \COMMENT{reference set}
\FOR{each $C_j \in F_t$}
    \STATE $O_j \leftarrow L_j \cap R_t$
    \STATE $E_j \leftarrow L_j \setminus R_t$
    \IF{$O_j = \emptyset$ \textbf{ OR } $E_j = \emptyset$}
        \STATE assign Type Ia feedback to $C_j$
    \ELSE
        \STATE assign Type Ib feedback to $C_j$
    \ENDIF
\ENDFOR
\FOR{each $C_j \notin F_t$}
    \STATE assign feedback to $C_j$ per standard TM (unchanged)
\ENDFOR
\end{algorithmic}
\end{algorithm}

\subsection{Complexity}
TM-MCAF adds no asymptotic overhead to standard TM
training, only a small, bounded constant-factor cost.

Standard TM feedback for one training sample costs $O(m \cdot \bar{d})$, where
$m$ is the number of clauses and $\bar{d}$ the average literal count per
clause, dominated by clause evaluation. Our method adds two lightweight steps
on top of this, both bounded by the same order:

\begin{itemize}
\item Building the reference set $R_t$---scanning the firing clauses $F_t$ to
find the minimal ones and union their literals costs
$O(|F_t| \cdot \bar{d}) \leq O(m \cdot \bar{d})$.
\item Comparing each firing clause to $R_t$---computing $O_j = L_j \cap R_t$
and $E_j = L_j \setminus R_t$ per clause costs $O(\bar{d})$ each, giving
$O(|F_t| \cdot \bar{d}) \leq O(m \cdot \bar{d})$ overall.
\end{itemize}

Total added cost per sample is therefore $O(m \cdot \bar{d})$, the same order
as one standard feedback pass, not a new complexity class. Since literals come
from a small, fixed universe ($2o$ possible literals for $o$ features), $L_j$
and $R_t$ can be stored as bit-vectors, reducing the overlap/excess
computation to a few word-level bitwise operations ($O(o/W)$, effectively
$O(1)$ for realistic feature counts).

Over $E$ epochs and $N_{\text{train}}$ samples, total training cost remains
$O(E \cdot N_{\text{train}} \cdot m \cdot \bar{d})$, matching standard TM with a larger
(bitmask-shrinkable) constant. $R_t$ is transient, rebuilt per sample and
discarded after use, requiring only $O(o)$ temporary space and no persistent
memory across training.

\section{Experiments}
\label{sec:experiments}

\subsection{Experimental Setup}
\label{sec:experimental_setup}

\paragraph{Hardware.}
All experiments were run on a MacBook Pro (Apple M3, 16GB RAM).

\paragraph{Baselines.}
We compare TM, TM3, and our proposed TM-MCAF, all using weighted clauses. 

\paragraph{Datasets and Preprocessing.}
We evaluate our approach on four categories of datasets sourced from the bnlearn \cite{jstatsoft09}, OpenML \cite{OpenML2025}, and Keras repositories, each of which undergoes type-specific preprocessing in order to produce binary \texttt{uint32} literals for TM input, as has been summarised in Table~\ref{tab:datasets}. For the IMDB and REUTERS datasets, the vocabulary is limited to the 5,000 most frequent words. For REUTERS, only the top 10 most frequent classes are used, following the standard benchmark setup.

\begin{table}[htbp]
\centering
\small
\begin{tabular}{>{\raggedright\arraybackslash}p{0.42\columnwidth}>{\raggedright\arraybackslash}p{0.42\columnwidth}}
\toprule
Dataset & Preprocessing \\
\midrule
PIGS, HAILFINDER (Bayesian) & Label-encoded $\rightarrow$ one-hot encoded \\
HIGGS, ELECTRICITY, MAGIC (Tabular) & Quantile-binned (10 bins) $\rightarrow$ OHE \\
PHISHING (Tabular) & OHE directly \\
MNIST, FMNIST, KMNIST (Image) & Threshold-binarized (pixel intensity $>$ 75 $\rightarrow$ 1) \\
IMDB, REUTERS (Text) & Multi-hot bag-of-words \\
\bottomrule
\end{tabular}
\caption{Datasets and their Preprocessing Pipelines.}
\label{tab:datasets}
\end{table}

\paragraph{Splits and Class Balance.}
We make use of a stratified 80/20 train/test split, or else each dataset's native split, wherever available (IMDB, REUTERS). 
All the encoders/binarizers are fitted on the training split only, so as to prevent leakage. RandomOverSampler is applied only on the training data, in order to correct for class imbalance.

\paragraph{Configuration and Evaluation Protocol.}
Hyperparameters ($C$, $T$, $S$) are fixed within each category across all three methods, so method choice is the only varying factor. We report mean $\pm$ standard deviation over 10 seeds for test accuracy, training time, and average clause size. Table~\ref{tab:hyperparams} summarizes the configuration; hyperparameter selection is detailed in the technical supplement.

\begin{table}[htbp]
\centering
\small
\begin{tabular}{lcccc}
\toprule
Category & $C$ & $T$ & $S$ & Epochs \\
\midrule
Bayesian & 100 & 1000 & 1 & 10 \\
Tabular & 100 & 1000 & 1 & 10 \\
Text & 50 & 1000 & 1 & 10 \\
Image & 1000 & 5000 & 10 & 10 \\
\bottomrule
\end{tabular}
\caption{Hyperparameter Configuration.}
\label{tab:hyperparams}
\end{table}

\subsection{Results}
\label{sec:results}

\subsubsection{Main Comparison}
\label{sec:main-results}

Table~\ref{tab:main_results} compares standard TM, TM3, and TM-MCAF across 15 datasets at a fixed 10-epoch
training budget matched across methods. On accuracy, TM-MCAF matches or improves upon standard TM in 10 out of 15 datasets, with the largest gains being observed on WindFieldMt ($+2.27$pp), HIGGS ($+1.92$pp), and ELECTRICITY ($+1.13$pp), and a mean improvement of $+0.44$pp overall. 

The clause-size results are far more decisive: TM-MCAF produces a smaller average clause size than both TM and TM3 on every single dataset, without exception, across all five categories, right from compact Bayesian networks (2–4 literals/clause) to text datasets like REUTERS, wherein the clause size drops from 196 under TM to under 10 under TM-MCAF. Averaged across all 15 datasets, TM-MCAF reduces clause size by 62\% relative to TM and by 56\% relative to TM3, with the text and image datasets showing the largest absolute reductions, on account of their naturally larger starting clause sizes. 

\paragraph{Statistical Significance.} To verify the results across datasets, we used the Wilcoxon signed-rank test. TM-MCAF achieved a significant reduction in clause size compared to both TM and TM3 on all 15 datasets ($p = 6.1 \times 10^{-5}$). Accuracy was better on 10/15 datasets than TM and 11/15 datasets than TM3, but these improvements were not statistically significant ($p = 0.121$ and $p = 0.073$). This confirms that TM-MCAF reduces clause size without sacrificing accuracy.

\begin{table*}[htbp]
\centering
\footnotesize
\setlength{\tabcolsep}{2pt}
\begin{tabular}{llccccccccc}

\toprule
& & \multicolumn{3}{c}{Accuracy (\%)} & \multicolumn{3}{c}{Avg. Clause Size} & $\Delta$ & \multicolumn{2}{c}{Compr.} \\
\cmidrule(lr){3-5}\cmidrule(lr){6-8}\cmidrule(lr){9-9}\cmidrule(lr){10-11}
Category & Dataset & TM & TM3 & TM-MCAF & TM & TM3 & TM-MCAF & TM & TM & TM3 \\
\midrule
\multicolumn{11}{l}{\textit{Bayesian (PIGS)}} \\
& p48124091 & \textbf{59.52 $\pm$ 1.60} & 58.36 $\pm$ 0.87 & 59.23 $\pm$ 1.25 & 3.34 $\pm$ 0.04 & 3.02 $\pm$ 0.02 & \textbf{2.43 $\pm$ 0.04} & $-0.29$ & 27\% & 20\% \\
& p82265990 & 68.64 $\pm$ 0.79 & 68.94 $\pm$ 1.12 & \textbf{69.30 $\pm$ 1.27} & 3.85 $\pm$ 0.04 & 3.26 $\pm$ 0.03 & \textbf{2.77 $\pm$ 0.02} & $+0.66$ & 28\% & 15\% \\
& p82154888 & 68.97 $\pm$ 0.94 & 68.57 $\pm$ 0.92 & \textbf{69.36 $\pm$ 0.83} & 3.74 $\pm$ 0.05 & 3.31 $\pm$ 0.03 & \textbf{2.70 $\pm$ 0.05} & $+0.39$ & 28\% & 18\% \\
\midrule
\multicolumn{11}{l}{\textit{Bayesian (HAILFINDER)}} \\
& WindFieldMt & 69.61 $\pm$ 0.85 & 70.99 $\pm$ 0.84 & \textbf{71.88 $\pm$ 1.06} & 12.41 $\pm$ 0.55 & 11.83 $\pm$ 0.10 & \textbf{4.37 $\pm$ 0.29} & $+2.27$ & 65\% & 63\% \\
& CombMoisture & 63.25 $\pm$ 1.11 & \textbf{63.36 $\pm$ 1.15} & 62.73 $\pm$ 1.79 & 9.01 $\pm$ 0.06 & 8.86 $\pm$ 0.31 & \textbf{3.30 $\pm$ 0.04} & $-0.52$ & 63\% & 63\% \\
& CurPropConv & 53.73 $\pm$ 1.31 & \textbf{54.27 $\pm$ 1.30} & 53.30 $\pm$ 1.66 & 9.92 $\pm$ 0.20 & 9.79 $\pm$ 0.23 & \textbf{3.70 $\pm$ 0.14} & $-0.43$ & 63\% & 62\% \\
\midrule
\multicolumn{11}{l}{\textit{Tabular (UCI)}} \\
& HIGGS & 66.19 $\pm$ 0.15 & 67.03 $\pm$ 0.62 & \textbf{68.11 $\pm$ 0.12} & 6.76 $\pm$ 0.08 & 6.38 $\pm$ 0.05 & \textbf{3.69 $\pm$ 0.05} & $+1.92$ & 45\% & 42\% \\
& ELECTRICITY & 79.23 $\pm$ 0.71 & 78.34 $\pm$ 0.50 & \textbf{80.36 $\pm$ 0.52} & 9.30 $\pm$ 0.03 & 7.23 $\pm$ 0.08 & \textbf{2.96 $\pm$ 0.08} & $+1.13$ & 68\% & 59\% \\
& MAGIC & 83.21 $\pm$ 0.83 & 81.67 $\pm$ 0.90 & \textbf{84.01 $\pm$ 0.90} & 8.86 $\pm$ 0.42 & 7.48 $\pm$ 0.07 & \textbf{3.16 $\pm$ 0.07} & $+0.80$ & 64\% & 58\% \\
& PHISHING & 93.87 $\pm$ 0.54 & 93.81 $\pm$ 0.33 & \textbf{93.94 $\pm$ 0.58} & 16.96 $\pm$ 0.95 & 14.43 $\pm$ 0.37 & \textbf{3.63 $\pm$ 0.08} & $+0.07$ & 79\% & 75\% \\
\midrule
\multicolumn{11}{l}{\textit{Image}} \\
& MNIST & 96.77 $\pm$ 0.08 & 96.62 $\pm$ 0.09 & \textbf{96.85 $\pm$ 0.04} & 47.29 $\pm$ 0.47 & 47.67 $\pm$ 0.42 & \textbf{8.49 $\pm$ 0.05} & $+0.08$ & 82\% & 82\% \\
& FMNIST & 86.24 $\pm$ 0.31 & \textbf{86.29 $\pm$ 0.30} & 85.97 $\pm$ 0.29 & 22.87 $\pm$ 0.28 & 23.07 $\pm$ 0.35 & \textbf{6.02 $\pm$ 0.05} & $-0.27$ & 74\% & 74\% \\
& KMNIST & \textbf{92.73 $\pm$ 0.11} & 92.34 $\pm$ 0.13 & 92.62 $\pm$ 0.05 & 17.99 $\pm$ 0.13 & 18.06 $\pm$ 0.17 & \textbf{6.44 $\pm$ 0.03} & $-0.11$ & 64\% & 64\% \\
\midrule
\multicolumn{11}{l}{\textit{Text}} \\
& IMDB & 85.30 $\pm$ 0.18 & 84.33 $\pm$ 0.24 & \textbf{86.19 $\pm$ 1.77} & 112.18 $\pm$ 9.90 & 37.87 $\pm$ 0.67 & \textbf{16.23 $\pm$ 0.69} & $+0.89$ & 86\% & 57\% \\
& REUTERS & 84.80 $\pm$ 0.21 & \textbf{85.26 $\pm$ 0.69} & 84.86 $\pm$ 0.32 & 196.15 $\pm$ 11.51 & 188.19 $\pm$ 27.36 & \textbf{9.77 $\pm$ 0.29} & $+0.06$ & 95\% & 95\% \\
\midrule
\multicolumn{2}{l}{Average} & 76.80 & 76.68 & \textbf{77.25} & 32.04 & 26.03 & \textbf{5.31} & $+0.44$ & 62\% & 56\% \\
\bottomrule
\end{tabular}
\caption{Test accuracy (\%) and average clause size (literals/clause), reported as mean $\pm$ standard deviation, for TM, TM3, and TM-MCAF. $\Delta$(TM) $=$ TM-MCAF acc.\ $-$ TM acc. Compr.(TM) $= 1-|\text{TM-MCAF}|/|\text{TM}|$; Compr.(TM3) $= 1-|\text{TM-MCAF}|/|\text{TM3}|$.}
\label{tab:main_results}
\end{table*}

\subsubsection{Markov Blanket Recovery on Bayesian Networks}
\label{sec:mb-recovery}

Table~\ref{tab:main_results} shows that TM-MCAF produces much smaller clauses without reducing accuracy. To understand this reduction, we used ground-truth MB (parents, children, co-parents --- average size $3.66$ for PIGS, $3.54$ for HAILFINDER) from the \texttt{bnlearn} datasets. For each learned clause, we mapped literals back to their corresponding features and measured \emph{wrong features} (features outside the true MB) and \emph{missing features}(MB features not included in the clause). We report both the average per clause and the total across all clauses as shown in Table~\ref{tab:markov_blanket}.

Given blankets of only 3--4 variables, the larger clauses generated by the TM include many irrelevant features. TM-MCAF mainly removes these unnecessary features. Compared to TM and TM3, it reduces wrong features per clause by 32--39\% on PIGS and 58--59\% on HAILFINDER. It also reduces the total number of wrong features by 17--18\% on PIGS and by 4--24\% on HAILFINDER, with the largest reduction being seen on WindFieldMt.

Although TM-MCAF uses fewer features per clause, it preserves overall MB coverage. The total missing features are zero for 5 of 6 nodes, and only $0.33 \pm 0.58$ on CURPROPCONV, the same as TM3. The slight increase in missing features per clause reflects their distribution across more, shorter clauses rather than feature loss, while the substantial reduction in irrelevant features produces smaller, more meaningful clauses.

\begin{table*}[htbp]
\centering
\small
\setlength{\tabcolsep}{2pt}
\begin{tabular}{llrccc}
\toprule
Dataset & Node & Metric & TM & TM3 & TM-MCAF \\
\midrule
\multirow{12}{*}{PIGS}
 & \multirow{4}{*}{p48124091}
   & Wrong/Clause    & 1.99 $\pm$ 0.03   & 2.02 $\pm$ 0.01   & 1.27 $\pm$ 0.02 \\
 & & Missing/Clause  & 0.79 $\pm$ 0.02   & 1.01 $\pm$ 0.01   & 0.90 $\pm$ 0.01 \\
 & & Total Wrong     & 292.67 $\pm$ 6.03 & 303.33 $\pm$ 4.04 & 243.00 $\pm$ 9.17 \\
 & & Total Missing   & 0.00 $\pm$ 0.00   & 0.00 $\pm$ 0.00   & 0.00 $\pm$ 0.00 \\
\cmidrule(lr){2-6}
 & \multirow{4}{*}{p82265990}
   & Wrong/Clause    & 1.85 $\pm$ 0.07   & 1.82 $\pm$ 0.03   & 1.23 $\pm$ 0.05 \\
 & & Missing/Clause  & 2.16 $\pm$ 0.02   & 2.57 $\pm$ 0.03   & 2.47 $\pm$ 0.02 \\
 & & Total Wrong     & 284.33 $\pm$ 5.03 & 284.33 $\pm$ 3.21 & 234.33 $\pm$ 14.05 \\
 & & Total Missing   & 0.00 $\pm$ 0.00   & 0.00 $\pm$ 0.00   & 0.00 $\pm$ 0.00 \\
\cmidrule(lr){2-6}
 & \multirow{4}{*}{p82154888}
   & Wrong/Clause    & 1.96 $\pm$ 0.05   & 1.91 $\pm$ 0.01   & 1.19 $\pm$ 0.01 \\
 & & Missing/Clause  & 2.35 $\pm$ 0.03   & 2.63 $\pm$ 0.04   & 2.53 $\pm$ 0.06 \\
 & & Total Wrong     & 270.67 $\pm$ 4.04 & 278.33 $\pm$ 4.51 & 223.67 $\pm$ 6.81 \\
 & & Total Missing   & 0.00 $\pm$ 0.00   & 0.00 $\pm$ 0.00   & 0.00 $\pm$ 0.00 \\
\midrule
\multirow{12}{*}{HAILFINDER}
 & \multirow{4}{*}{WindFieldMt}
   & Wrong/Clause    & 5.56 $\pm$ 0.26   & 5.56 $\pm$ 0.12   & 2.33 $\pm$ 0.12 \\
 & & Missing/Clause  & 0.01 $\pm$ 0.01   & 0.01 $\pm$ 0.01   & 0.15 $\pm$ 0.02 \\
 & & Total Wrong     & 50.00 $\pm$ 1.73  & 47.67 $\pm$ 1.53  & 38.00 $\pm$ 2.65 \\
 & & Total Missing   & 0.00 $\pm$ 0.00   & 0.00 $\pm$ 0.00   & 0.00 $\pm$ 0.00 \\
\cmidrule(lr){2-6}
 & \multirow{4}{*}{CombMoisture}
   & Wrong/Clause    & 5.11 $\pm$ 0.06   & 5.11 $\pm$ 0.10   & 2.10 $\pm$ 0.04 \\
 & & Missing/Clause  & 2.44 $\pm$ 0.03   & 2.58 $\pm$ 0.02   & 3.07 $\pm$ 0.01 \\
 & & Total Wrong     & 45.67 $\pm$ 1.53  & 47.67 $\pm$ 0.58  & 43.33 $\pm$ 3.79 \\
 & & Total Missing   & 0.00 $\pm$ 0.00   & 0.00 $\pm$ 0.00   & 0.00 $\pm$ 0.00 \\
\cmidrule(lr){2-6}
 & \multirow{4}{*}{CurPropConv}
   & Wrong/Clause    & 4.36 $\pm$ 0.03   & 4.36 $\pm$ 0.06   & 1.81 $\pm$ 0.06 \\
 & & Missing/Clause  & 3.38 $\pm$ 0.05   & 3.51 $\pm$ 0.05   & 4.53 $\pm$ 0.06 \\
 & & Total Wrong     & 47.00 $\pm$ 1.00  & 47.33 $\pm$ 0.58  & 45.00 $\pm$ 1.00 \\
 & & Total Missing   & 0.00 $\pm$ 0.00   & 0.33 $\pm$ 0.58   & 0.33 $\pm$ 0.58 \\
\bottomrule
\end{tabular}
\caption{Per-node Markov blanket feature analysis.}
\label{tab:markov_blanket}
\end{table*}

\subsubsection{Convergence Behavior}
\label{sec:convergence}

\begin{figure}[htbp]
\centering
\includegraphics[width=\linewidth]{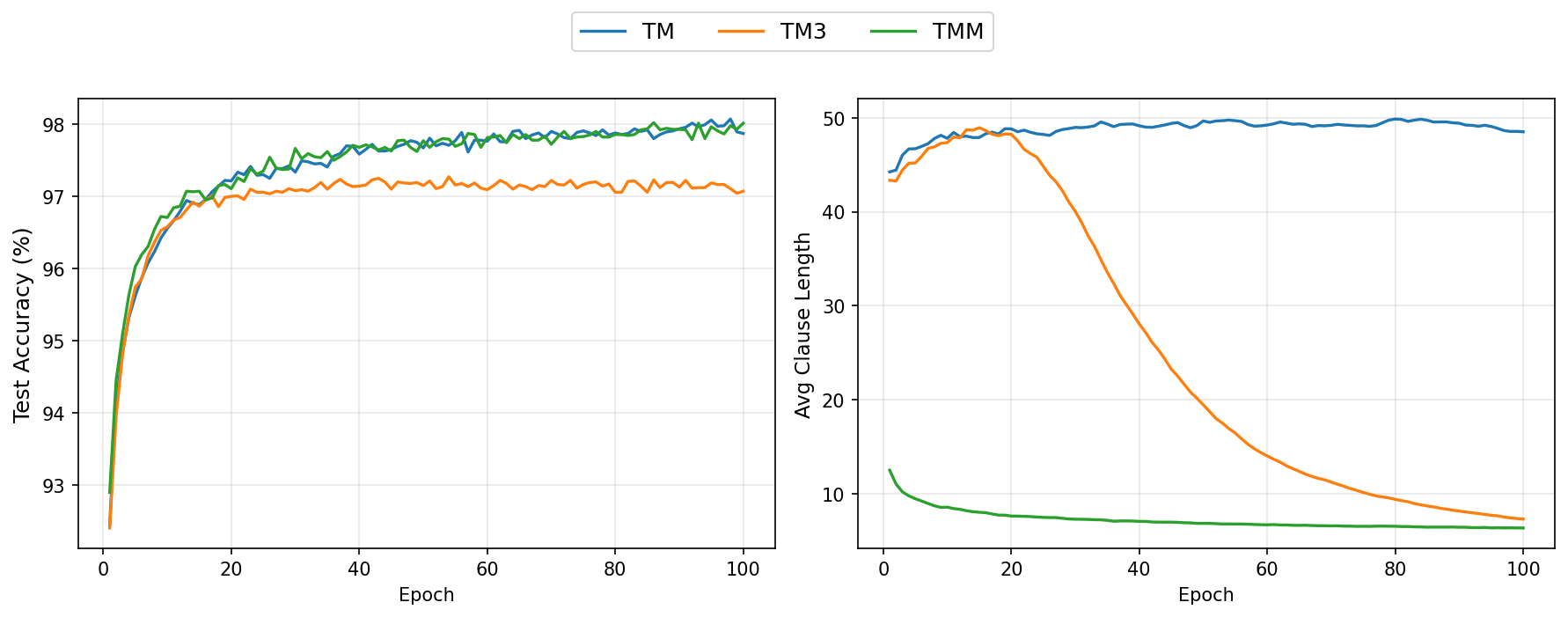}
\caption{Test accuracy (left) and average clause length (right) for TM, TM3, and TM-MCAF on the MNIST dataset.}
\label{fig:mnist-epoch-img}
\end{figure}

\begin{figure}[htbp]
\centering
\includegraphics[width=\linewidth]{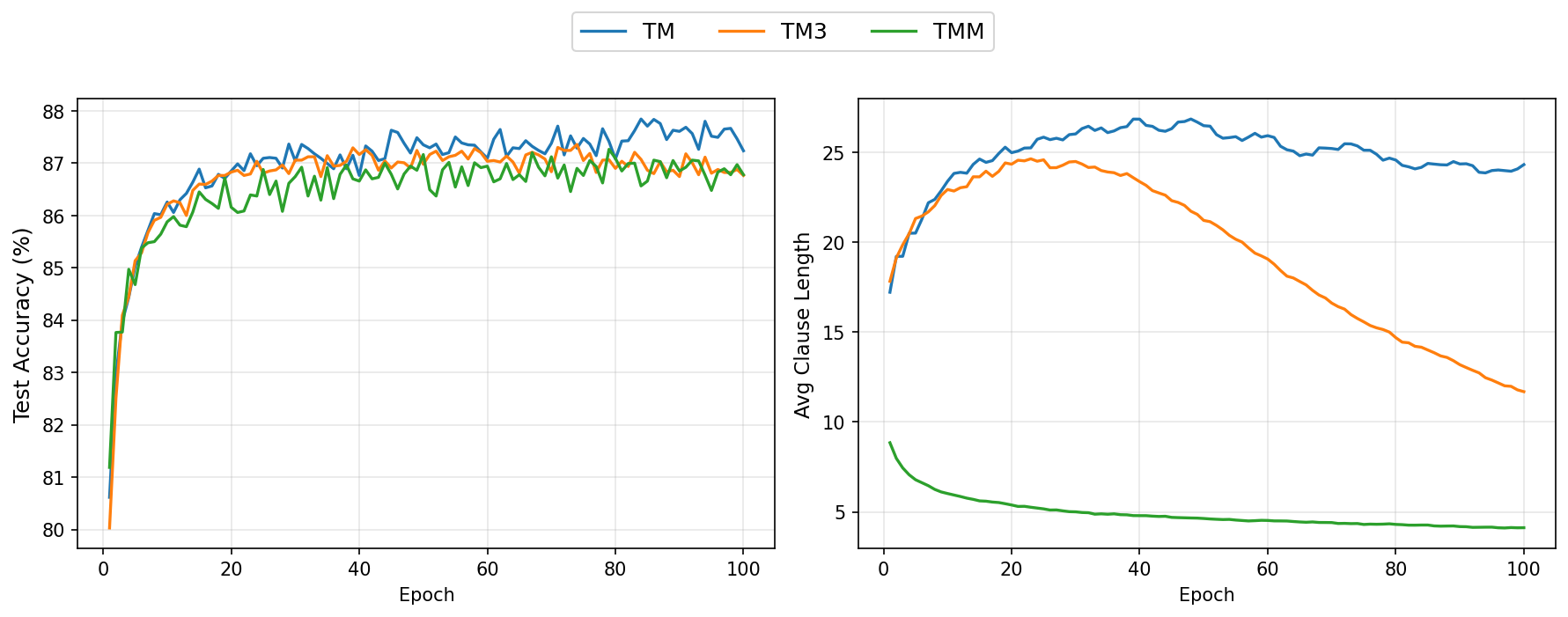}
\caption{Test accuracy (left) and average clause length (right) for TM, TM3, and TM-MCAF on the FMNIST dataset.}
\label{fig:fmnist-epoch-img}
\end{figure}

\begin{figure}[htbp]
\centering
\includegraphics[width=\linewidth]{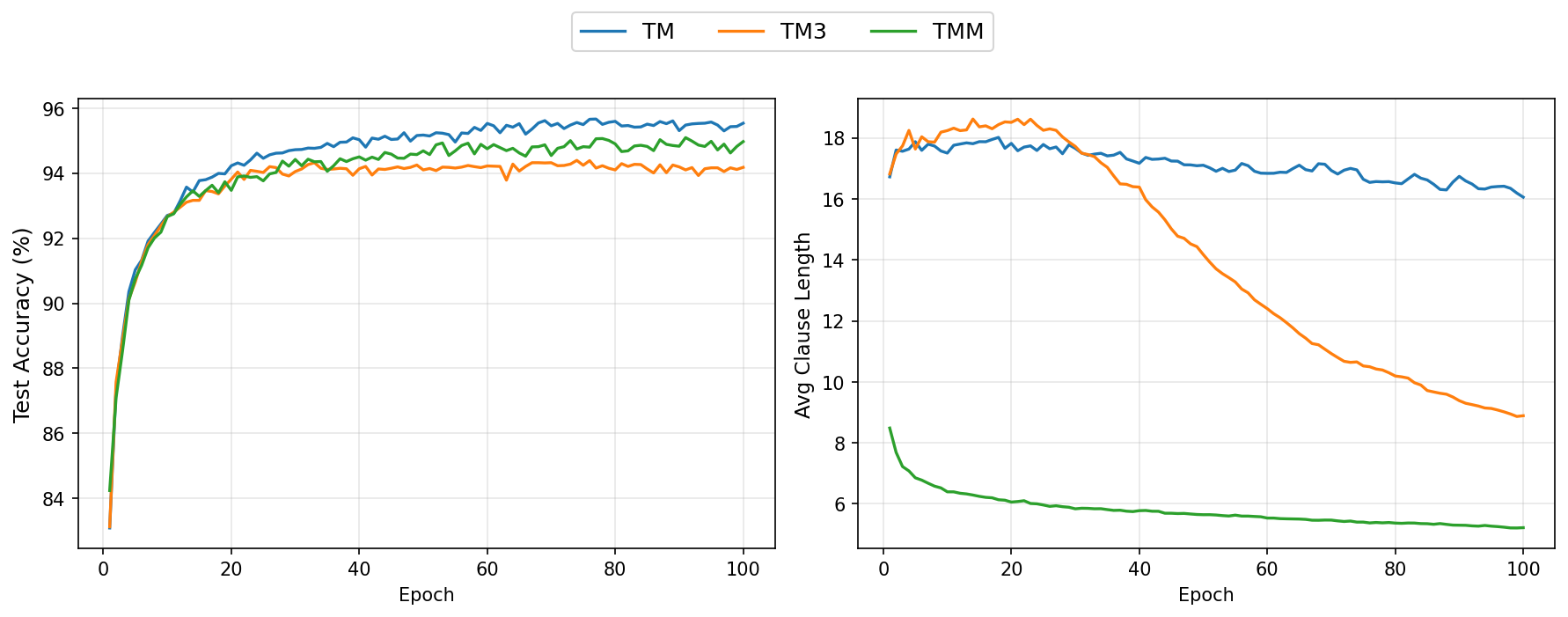}
\caption{Test accuracy (left) and average clause length (right) for TM, TM3, and TM-MCAF on the KMNIST dataset.}
\label{fig:kmnist-epoch-img}
\end{figure}

\begin{figure}[htbp]
\centering
\includegraphics[width=\linewidth]{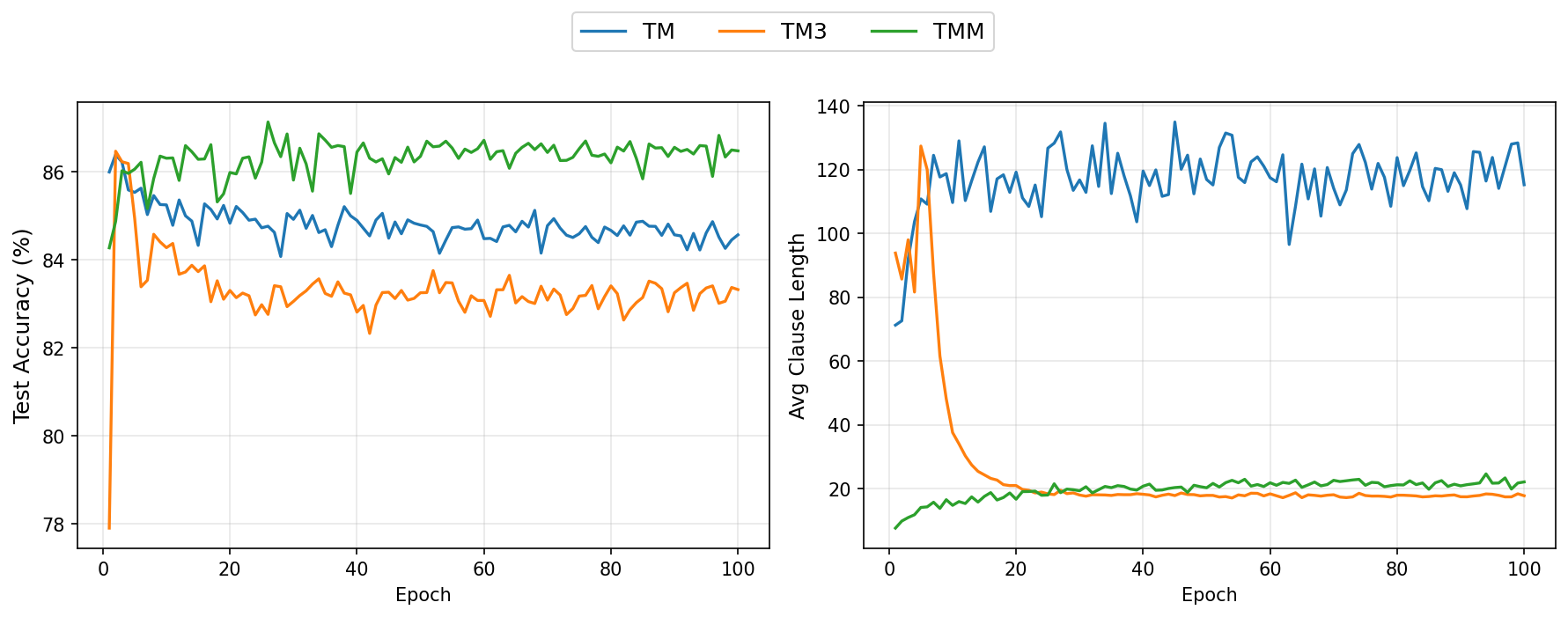}
\caption{Test accuracy (left) and average clause length (right) for TM, TM3, and TM-MCAF on the IMDB dataset.}
\label{fig:imdb-epoch-img}
\end{figure}

\begin{figure}[htbp]
\centering
\includegraphics[width=\linewidth]{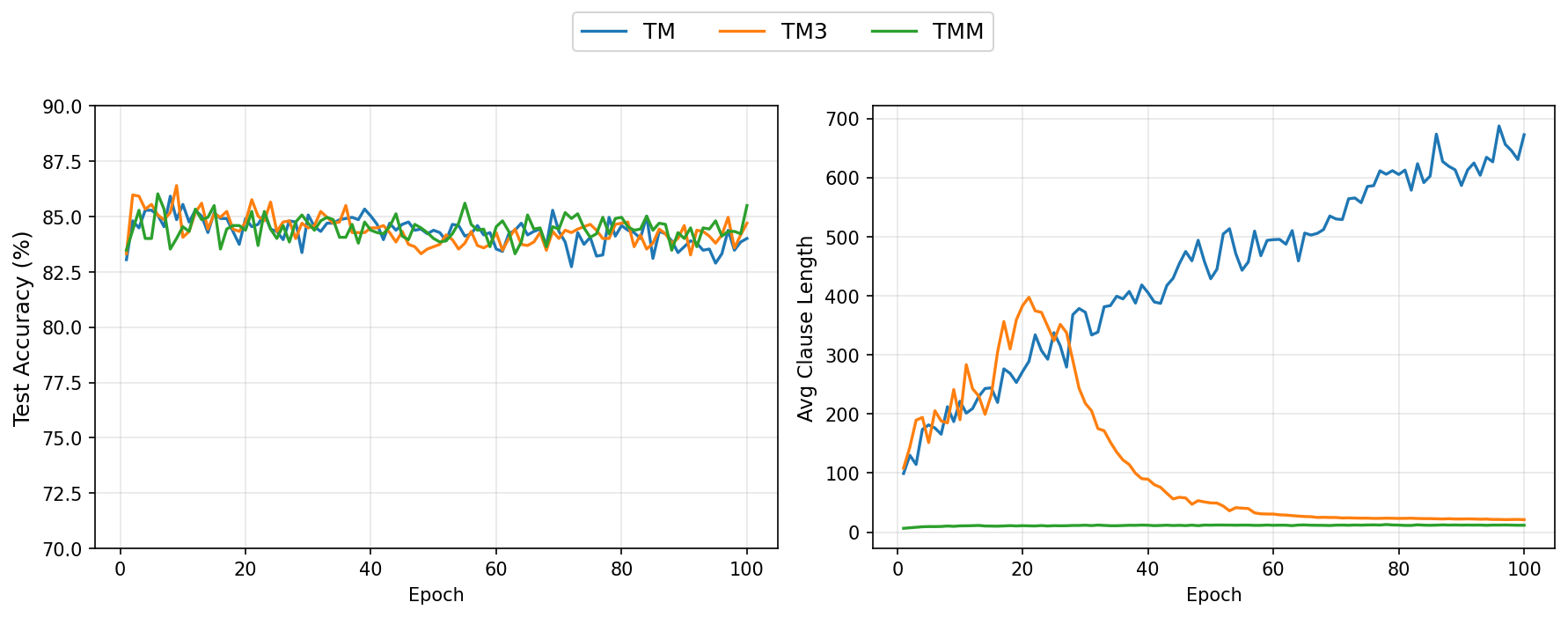}
\caption{Test accuracy (left) and average clause length (right)for TM, TM3, and TM-MCAF on the REUTERS dataset.}
\label{fig:reuters-epoch-img}
\end{figure}

To understand the training dynamics behind Table~\ref{tab:main_results},
we track test accuracy and average clause size over 100 epochs on
three image datasets (MNIST, FMNIST, KMNIST; Figures~\ref{fig:mnist-epoch-img}--\ref{fig:kmnist-epoch-img})
and two text datasets (IMDB, REUTERS; Figures~\ref{fig:imdb-epoch-img}--\ref{fig:reuters-epoch-img}).

Figures~\ref{fig:mnist-epoch-img}--\ref{fig:reuters-epoch-img} (left plots) show test accuracy converging rapidly for all three methods on every dataset, typically within the first 10–15 epochs, and remaining essentially flat thereafter — final accuracies across TM, TM3, and TM-MCAF differ by at most $\sim$1.5pp on any given dataset (e.g., MNIST: 97.87/97.07/98.01; REUTERS: 84.01/84.70/85.49), confirming that clause reduction does not affect performance.

The right-hand Figures~\ref{fig:mnist-epoch-img}--\ref{fig:reuters-epoch-img} reveal three distinct compression dynamics. TM-MCAF compresses immediately and remains compact thereafter: clause size drops close to its final value within 10--20 epochs on the image datasets, and stays within a narrow, stable band throughout on the text datasets. By contrast, TM3 compresses later and more gradually, with convergence varying by dataset. On image datasets, clause size declines after 20-40 epochs and continues decreasing beyond epoch 100. On IMDB, compression occurs rapidly between epochs 5-20, while on REUTERS it begins around epochs 20-25 and continues until roughly epochs 60-70. TM shows no compression whatsoever: clause size plateaus at a high value on the image datasets, and grows continuously without bound on the text datasets, most sharply so on REUTERS ($\sim$221 literals at epoch 10, going up to over 670 by epoch 100).
Taken together, TM-MCAF's advantage in Table~\ref{tab:main_results} is not merely a smaller final clause size, but a more reliable trajectory altogether: it reaches compact, stable clauses almost immediately, whereas TM3 requires most of the training run to catch up, and standard TM never compresses at all within the epoch budget under consideration.

\subsubsection{Interpretability}
\label{sec:Interpretability}
Clause size and MB recovery quantify how much of a clause is redundant, but not which input pixels a trained model actually relies on to make a given prediction. 
TM interpretability at the level of individual predictions has been built on weighted aggregation of
activated clauses. 
\citet{11300414} introduce a local-interpretation procedure that accumulates positive and negative literal contributions from activated clauses ($I^+$, $I^-$), weighted by clause weight, into $I = I^+ - I^-$. 
\citet{doi:10.1021/acs.jcim.5c03109} formalized this same weighted-aggregation principle as a closed-form literal-importance measure, the WAC score (Weights $\times$ Activations $\times$ Clauses), $\mathrm{WAC} = (w \odot a)^T C = \sum_i w_i a_i c_i$, summing over activated clauses the product of each clause's weight, its activation, and
its included literals. 
We compute per-pixel maps for MNIST, FMNIST, and KMNIST using this same weighted-aggregation principle, and follow the normalization procedure of \citet{11300414} to visualize the result. 
For each pixel, we accumulate the vote of every clause that fires on the image and votes toward the
sample's class. 
Votes are split into evidence that the pixel should be active (positive, red) and evidence that it should be inactive (negative, blue), each range normalized to $[-1, 1]$ per image. 
We apply this to one randomly sampled test image per class, comparing standard TM, TM3, and TM-MCAF after full training convergence. 
A pixel near zero (grey) indicates unimportant features.

\begin{figure}[htbp]
    \begin{center}
        \includegraphics[width=0.95\linewidth]{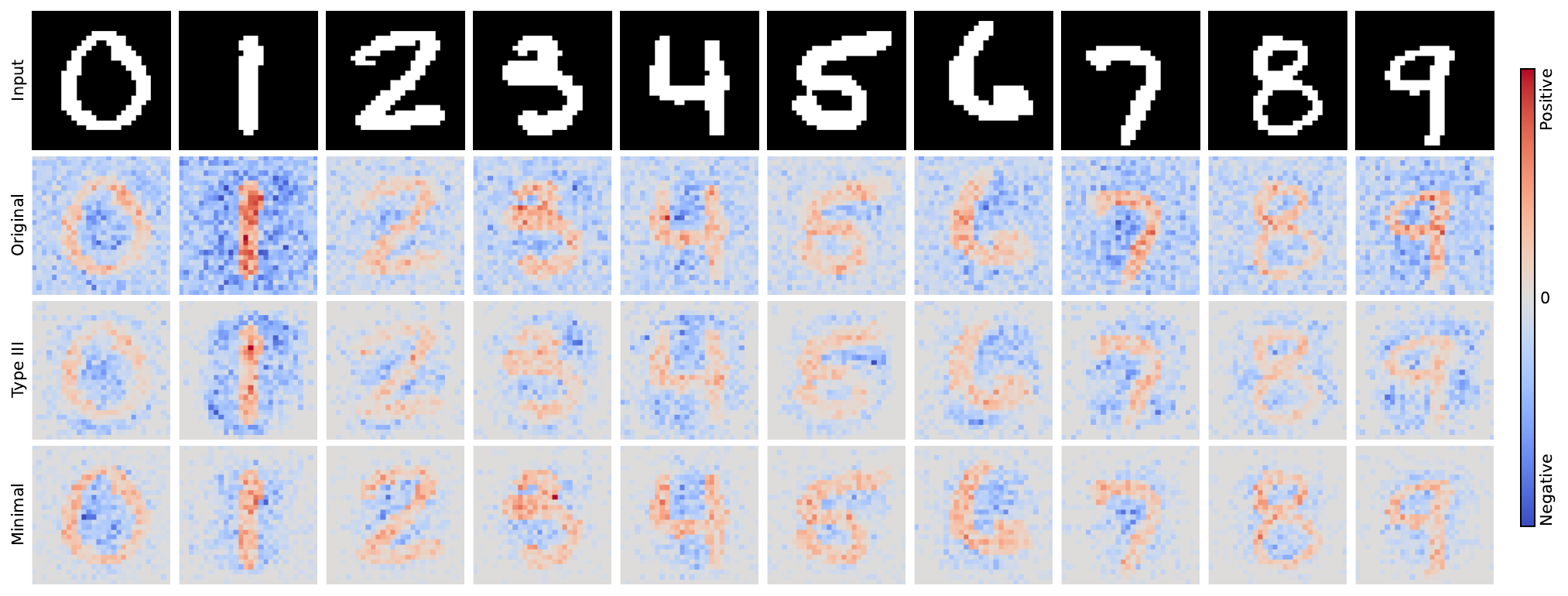}
    \end{center}
    \caption{Per-pixel literal-contribution heatmaps on MNIST, one test
    image per class (0--9), comparing TM, TM3, and TM-MCAF. Red indicates evidence for
    the pixel being active, blue for inactive.}\label{fig:mnist_inter}
\end{figure}

\begin{figure}[htbp]
    \begin{center}
        \includegraphics[width=0.95\linewidth]{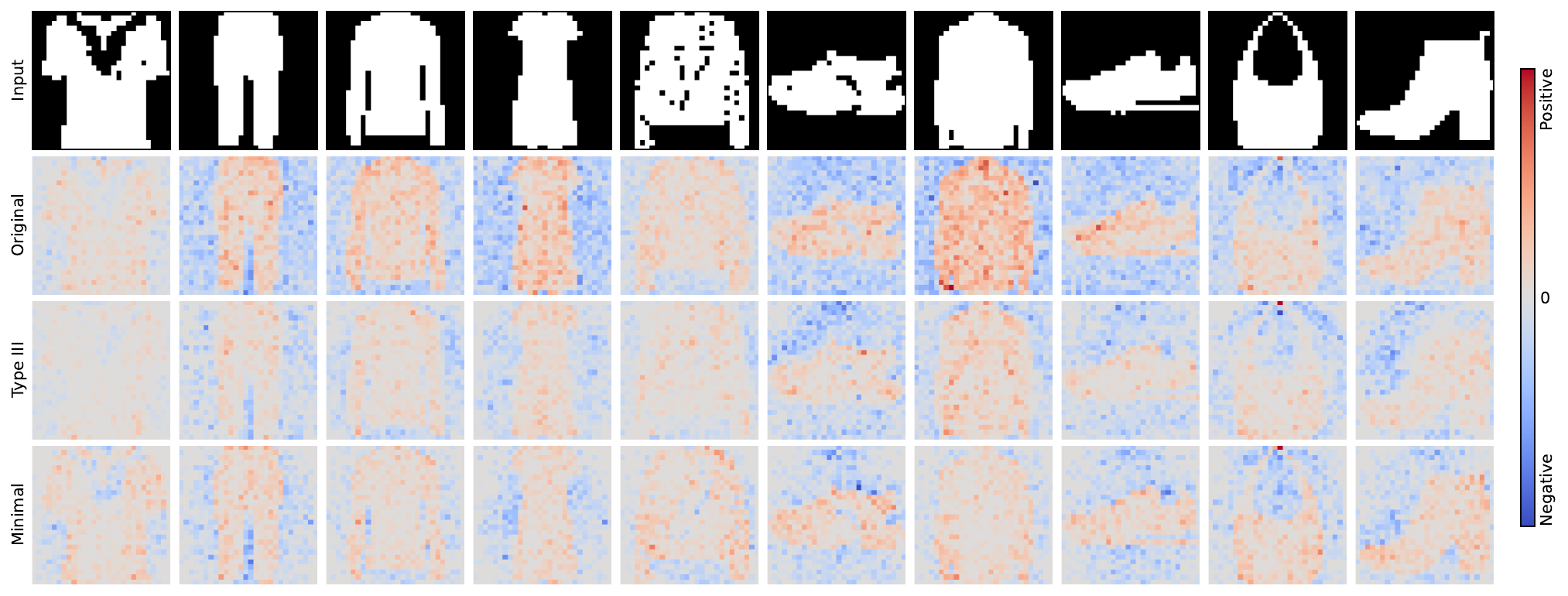}
    \end{center}
    \caption{Per-pixel literal-contribution heatmaps on FMNIST, one test
    image per class, comparing TM, TM3, and TM-MCAF. Red indicates evidence for the pixel
    being active, blue for inactive.}\label{fig:fmnist_inter}
\end{figure}

\begin{figure}[hb]
    \begin{center}
        \includegraphics[width=0.95\linewidth]{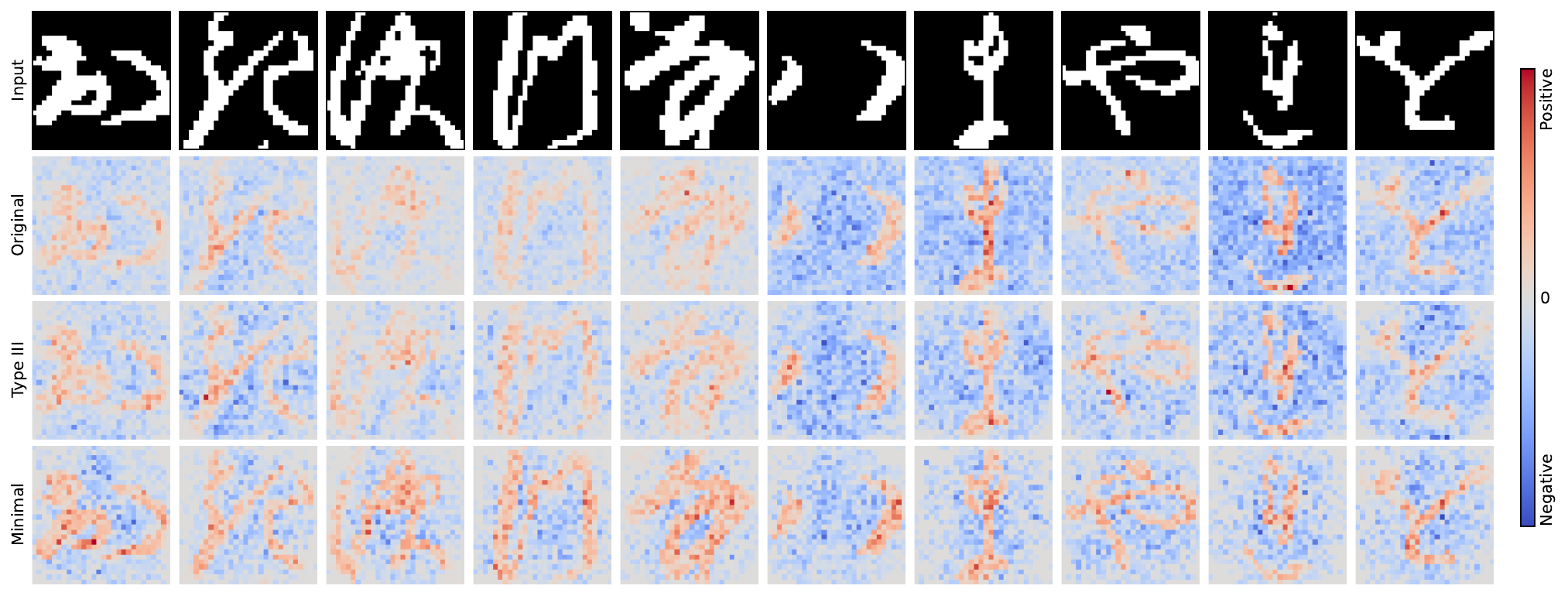}
    \end{center}
    \caption{Per-pixel literal-contribution heatmaps on KMNIST
    (Kuzushiji-MNIST), one test image per class, comparing TM, TM3, and TM-MCAF. Red
    indicates evidence for the pixel being active, blue for
    inactive.}\label{fig:kmnist_inter}
\end{figure}

Figures~\ref{fig:mnist_inter}, \ref{fig:fmnist_inter}, and \ref{fig:kmnist_inter} show the resulting maps. Under standard TM, both positive and negative evidence spreads diffusely across the image, reflecting the long, literal-heavy clauses reported in Section~\ref{sec:main-results}. 
TM3 and TM-MCAF both highlight far fewer pixels, consistent with their lower clause density, and both suppress most of the negative (blue) evidence that dominates TM. 
This is a direct interpretability gain, since a positive literal is easier to reason about than a negated one. 
TM-MCAF's remaining positive (red) evidence is brighter than TM3's, showing that it is not simply dropping negations but concentrating votes onto a smaller set of genuinely relevant positive features.

\section{Conclusion} \label{sec:Conclusion}

We introduced TM-MCAF, a feedback rule that prunes redundant literals using the shortest correctly firing clause as a local reference. Across 15 datasets, TM-MCAF preserved accuracy relative to TM and TM3 while reducing clause size on every dataset without exception, converging to its compact clause size far faster than TM3. MB analysis confirms that this compression removes genuinely irrelevant literals rather than useful ones, and per-pixel interpretability maps show the practical benefit of this: TM-MCAF concentrates its remaining evidence onto a small set of positive, genuinely relevant literals rather than spreading diffuse positive and negative evidence across the image as standard TM does. All of this is achieved without introducing new automata, independence testing, or additional hyperparameters. We do not claim formal guarantees of sufficiency or minimality, which remain directions for future work.

\bibliography{aaai2027}

@article{miller2019explanation,
  author = {Miller, Tim},
  title = {Explanation in artificial intelligence: Insights from the social sciences},
  volume = {267},
  pages = {1-38},
  year = {2019},
  doi = {https://doi.org/10.1016/j.artint.2018.07.007},
  issn = {0004-3702},
  URL = {https://www.sciencedirect.com/science/article/pii/S0004370218305988},
  journal = {Artificial Intelligence},
}

@article{https://doi.org/10.1002/widm.70075,
  author = {Fridkin, Shimon and Bendersky, Michael},
  title = {Interpretable Machine Learning: A Comprehensive Review of Foundations, Methods, and the Path Forward},
  volume = {16},
  number = {1},
  pages = {e70075},
  year = {2026},
  doi = {https://doi.org/10.1002/widm.70075},
  URL = {https://wires.onlinelibrary.wiley.com/doi/abs/10.1002/widm.70075},
  eprint = {https://wires.onlinelibrary.wiley.com/doi/pdf/10.1002/widm.70075},
  journal = {WIREs Data Mining and Knowledge Discovery},
}

@article{SHARMA20251200,
author = {Anshika Sharma and Shalli Rani and Mohammad Shabaz},
title = {A comprehensive review of explainable AI in cybersecurity: Decoding the black box},
volume = {11},
number = {6},
pages = {1200-1219},
year = {2025},
doi = {https://doi.org/10.1016/j.icte.2025.10.004},
issn = {2405-9595},
url = {https://www.sciencedirect.com/science/article/pii/S2405959525001584},
journal = {ICT Express},
}

@article{XU2025102721,
author = {Biao Xu and Guanci Yang},
  title = {Interpretability research of deep learning: A literature survey},
  volume = {115},
  pages = {102721},
  year = {2025},
  doi = {10.1016/j.inffus.2024.102721},
  issn = {1566-2535},
  url = {https://www.sciencedirect.com/science/article/pii/S1566253524004998},
  journal = {Information Fusion}
}

@article{doi:10.1021/acs.jcim.5c03109,
author = {Clarke, Paul F. A. and Cmelo, Ivan and Helin, Runar and Shende, Mayur Kishor and Granmo, Ole-Christoffer and Fayne, Darren},
  title = {The Tsetlin Machine: A “Third Way” in QSAR Modeling},
  volume = {66},
  number = {11},
  pages = {6250-6270},
  year = {2026},
  doi = {10.1021/acs.jcim.5c03109},
  note = {PMID: 42208944},
  URL = {https://doi.org/10.1021/acs.jcim.5c03109},
  eprint = {https://doi.org/10.1021/acs.jcim.5c03109},
  journal = {Journal of Chemical Information and Modeling},
}

@ARTICLE{9316190,
  author = {Abeyrathna, K. Darshana and Granmo, Ole-Christoffer and Goodwin, Morten},
  title = {Extending the Tsetlin Machine With Integer-Weighted Clauses for Increased Interpretability},
  volume = {9},
  number = {},
  pages = {8233-8248},
  year = {2021},
  doi = {10.1109/ACCESS.2021.3049569},
  journal = {IEEE Access},
}

@ARTICLE{8798633,
  author = {Berge, Geir Thore and Granmo, Ole-Christoffer and Tveit, Tor Oddbjørn and Goodwin, Morten and Jiao, Lei and Matheussen, Bernt Viggo},
  title = {Using the Tsetlin Machine to Learn Human-Interpretable Rules for High-Accuracy Text Categorization With Medical Applications},
  volume = {7},
  number = {},
  pages = {115134-115146},
  year = {2019},
  doi = {10.1109/ACCESS.2019.2935416},
  journal = {IEEE Access},
}

@article{Sharma_Yadav_Granmo_Jiao_2023,
  author = {Sharma, Jivitesh and Yadav, Rohan and Granmo, Ole-Christoffer and Jiao, Lei},
  title = {Drop {C}lause: {E}nhancing {P}erformance, {R}obustness and {P}attern {R}ecognition {C}apabilities of the {T}setlin {M}achine},
  volume = {37},
  number = {11},
  pages = {13547-13555},
  year = {2023},
  month = {Jun.},
  doi = {10.1609/aaai.v37i11.26588},
  url = {https://ojs.aaai.org/index.php/AAAI/article/view/26588},
  journal = {Proceedings of the AAAI Conference on Artificial Intelligence},
}

@misc{kruschel2024challengingperformanceinterpretabilitytradeoffevaluation,
title={Challenging the Performance-Interpretability Trade-off: An Evaluation of Interpretable Machine Learning Models}, 
author={Sven Kruschel and Nico Hambauer and Sven Weinzierl and Sandra Zilker and Mathias Kraus and Patrick Zschech},
year={2024},
eprint={2409.14429},
archivePrefix={arXiv},
primaryClass={cs.LG},
url={https://arxiv.org/abs/2409.14429}, 
}

@misc{granmo2023learningminimalistictsetlinmachine,
title={Learning Minimalistic Tsetlin Machine Clauses with Markov Boundary-Guided Pruning}, 
author={Ole-Christoffer Granmo and Per-Arne Andersen and Lei Jiao and Xuan Zhang and Christian Blakely and Tor Tveit},
year={2023},
eprint={2309.06315},
archivePrefix={arXiv},
primaryClass={cs.LG},
url={https://arxiv.org/abs/2309.06315}, 
}

@book{molnar2020interpretable,
  title={Interpretable Machine Learning},
  year={2020},
  author={Molnar, C.},
  isbn={9780244768522},
  url={https://books.google.no/books?id=jBm3DwAAQBAJ},
  publisher={Leanpub}
}

@inproceedings{ijcai2023p378,
  author    = {Abeyrathna, K. Darshana and Abouzeid, Ahmed A. O. and Bhattarai, Bimal and Giri, Charul and Glimsdal, Sondre and Granmo, Ole-Christoffer and Jiao, Lei and Saha, Rupsa and Sharma, Jivitesh and Tunheim, Svein A. and Zhang, Xuan},
  year      = {2023},
  title     = {Building Concise Logical Patterns by Constraining Tsetlin Machine Clause Size},
  booktitle = {Proceedings of the Thirty-Second International Joint Conference on
               Artificial Intelligence, {IJCAI-23}},
  editor    = {Edith Elkind},
  pages     = {3395--3403},
  publisher = {International Joint Conferences on Artificial Intelligence Organization},
  month     = {8},
  note      = {Main Track},
  doi       = {10.24963/ijcai.2023/378},
  url       = {https://doi.org/10.24963/ijcai.2023/378},
}

@INPROCEEDINGS{11300414,
  author = {Shende, Mayur Kishor and Granmo, Ole-Christoffer and Helin, Runar and Zadorozhny, Vladimir I. and Shafik, Rishad},
  year = {2025},
  title = {A Methodology for Transparent Logic-Based Classification Using a Multi-Task Convolutional Tsetlin Machine},
  booktitle = {2025 International Symposium on the Tsetlin Machine (ISTM)},
  pages = {9-16},
  volume = {},
  number = {},
  doi = {10.1109/ISTM67926.2025.00010},
}

@inproceedings{10.1145/2939672.2939778,
  author = {Ribeiro, Marco Tulio and Singh, Sameer and Guestrin, Carlos},
  year = {2016},
  title = {"Why Should I Trust You?": Explaining the Predictions of Any Classifier},
  booktitle = {Proceedings of the 22nd ACM SIGKDD International Conference on Knowledge Discovery and Data Mining},
  pages = {1135–1144},
  address = {New York, NY, USA},
  publisher = {Association for Computing Machinery},
  isbn = {9781450342322},
  url = {https://doi.org/10.1145/2939672.2939778},
  doi = {10.1145/2939672.2939778},
  numpages = {10},
  location = {San Francisco, California, USA},
  series = {KDD '16}
}

@inproceedings{3295222.3295230,
  author = {Lundberg, Scott M. and Lee, Su-In},
  year = {2017},
  title = {A unified approach to interpreting model predictions},
  booktitle = {Proceedings of the 31st International Conference on Neural Information Processing Systems},
  pages = {4768–4777},
  address = {Red Hook, NY, USA},
  publisher = {Curran Associates Inc.},
  isbn = {9781510860964},
  numpages = {10},
  location = {Long Beach, California, USA},
  series = {NIPS'17}
}

@article{Yadav_Jiao_Granmo_Goodwin_2021,
  author = {Yadav, Rohan K and Jiao, Lei and Granmo, Ole-Christoffer and Goodwin, Morten},
  title = {Human-{L}evel {I}nterpretable {L}earning for {A}spect-{B}ased {S}entiment {A}nalysis},
  volume = {35},
  number = {16},
  pages = {14203-14212},
  year = {2021},
  month = {May},
  doi = {10.1609/aaai.v35i16.17671},
  url = {https://ojs.aaai.org/index.php/AAAI/article/view/17671},
  journal = {Proceedings of the AAAI Conference on Artificial Intelligence},
}

@inproceedings{ijcai2022p616,
  author    = {Yadav, Rohan Kumar and Jiao, Lei and Granmo, Ole-Christoffer and Goodwin, Morten},
  year      = {2022},
  title     = {{R}obust {I}nterpretable {T}ext {C}lassification against {S}purious {C}orrelations {U}sing {AND}-{r}ules with {N}egation},
  booktitle = {Proceedings of the Thirty-First International Joint Conference on
               Artificial Intelligence, {IJCAI-22}},
  editor    = {Lud De Raedt},
  pages     = {4439--4446},
  publisher = {International Joint Conferences on Artificial Intelligence Organization},
  month     = {7},
  note      = {Main Track},
  doi       = {10.24963/ijcai.2022/616},
  url       = {https://doi.org/10.24963/ijcai.2022/616},
}

@inproceedings{NEURIPS2022_c2d550cf,
  author = {Seraj, Raihan and Sharma, Jivitesh and Granmo, Ole-Christoffer},
  year = {2022},
  title = {{T}setlin {M}achine for {S}olving {C}ontextual {B}andit {P}roblems},
  booktitle = {Advances in Neural Information Processing Systems},
  pages = {30194--30205},
  publisher = {Curran Associates, Inc.},
  editor = {S. Koyejo and S. Mohamed and A. Agarwal and D. Belgrave and K. Cho and A. Oh},
  url = {https://proceedings.neurips.cc/paper_files/paper/2022/file/c2d550cf3b2e177deb2d1720fb1e2710-Paper-Conference.pdf},
  volume = {35},
}

@article{Jeeru_article,
  author = {Jeeru, Sindhusha and Jiao, Lei and Andersen, Per-Arne and Granmo, Ole-Christoffer},
  title = {{I}nterpretable {R}ule-{B}ased {A}rchitecture for {GNSS} {J}amming {S}ignal {C}lassification},
  volume = {PP},
  pages = {1-1},
  year = {2025},
  month = {01},
  doi = {10.1109/JSEN.2025.3558966},
  journal = {IEEE Sensors Journal},
}

@inproceedings{qi2025fedtmos,
  author = {Shannon How Shi Qi and Jagmohan Chauhan and Geoff V. Merrett and Jonathon Hare},
  year = {2025},
  title = {Fed{TMOS}: {E}fficient {O}ne-{S}hot {F}ederated {L}earning with {T}setlin {M}achine},
  booktitle = {The Thirteenth International Conference on Learning Representations},
  url = {https://openreview.net/forum?id=44hcrfzydU}
}

@misc{tunheim2025alldigital86njframe65nmtsetlin,
      title={An {A}ll-{D}igital 8.6-nJ/{F}rame 65-nm {T}setlin {M}achine {I}mage {C}lassification {A}ccelerator},
      author={Svein Anders Tunheim and Yujin Zheng and Lei Jiao and Rishad Shafik and Alex Yakovlev and Ole-Christoffer Granmo},
      year={2025},
      eprint={2501.19347},
      archivePrefix={arXiv},
      primaryClass={cs.LG},
      url={https://arxiv.org/abs/2501.19347}, 
}

@ARTICLE{9881240,
  author = {Jiao, Lei and Zhang, Xuan and Granmo, Ole-Christoffer and Abeyrathna, Kuruge Darshana},
  title = {On the {C}onvergence of {T}setlin {M}achines for the {XOR} {O}perator},
  volume = {45},
  number = {5},
  pages = {6072-6085},
  year = {2023},
  doi = {10.1109/TPAMI.2022.3203150},
  journal = {IEEE Transactions on Pattern Analysis and Machine Intelligence},
}

@ARTICLE{9445039,
  author = {Zhang, Xuan and Jiao, Lei and Granmo, Ole-Christoffer and Goodwin, Morten},
  title = {On the {C}onvergence of {T}setlin {M}achines for the {IDENTITY}- and {NOT} {O}perators},
  volume = {44},
  number = {10},
  pages = {6345-6359},
  year = {2022},
  doi = {10.1109/TPAMI.2021.3085591},
  journal = {IEEE Transactions on Pattern Analysis and Machine Intelligence},
}

@misc{granmo2021tsetlinmachinegame,
      title={The {T}setlin {M}achine -- {A} {G}ame {T}heoretic {B}andit {D}riven {A}pproach to {O}ptimal {P}attern {R}ecognition with {P}ropositional {L}ogic}, 
      author={Ole-Christoffer Granmo},
      year={2021},
      eprint={1804.01508},
      archivePrefix={arXiv},
      primaryClass={cs.AI},
      url={https://arxiv.org/abs/1804.01508}, 
}

@article{jstatsoft09,
  author = {M. Scutari},
  title = {{Learning Bayesian Networks with the bnlearn R Package}},
  volume = {35},
  number = {3},
  pages = {1--22},
  year = {2010},
  url = {http://www.jstatsoft.org/v35/i03/},
  journal = {Journal of Statistical Software},
}

@article{OpenML2025,
  author = {Bernd Bischl and Giuseppe Casalicchio and Taniya Das and Matthias Feurer and Sebastian Fischer and Pieter Gijsbers and Subhaditya Mukherjee and Andreas C Müller and László Németh and Luis Oala and Lennart Purucker and Sahithya Ravi and Jan N van Rijn and Prabhant Singh and Joaquin Vanschoren and Jos van der Velde and Marcel Wever},
  title = {OpenML: Insights from 10 years and more than a thousand papers},
  volume = {6},
  number = {7},
  pages = {101317},
  year = {2025},
  doi = {10.1016/j.patter.2025.101317},
  publisher = {Cell Press},
  url = {https://www.cell.com/patterns/fulltext/S2666-3899(25)00165-5},
  journal = {Patterns},
}
\input
\appendix
\subsection{Hyperparameter Tuning}

\begin{figure*}[htbp]
\centering
\begin{subfigure}[b]{0.48\textwidth}
    \centering
    \includegraphics[width=\linewidth]{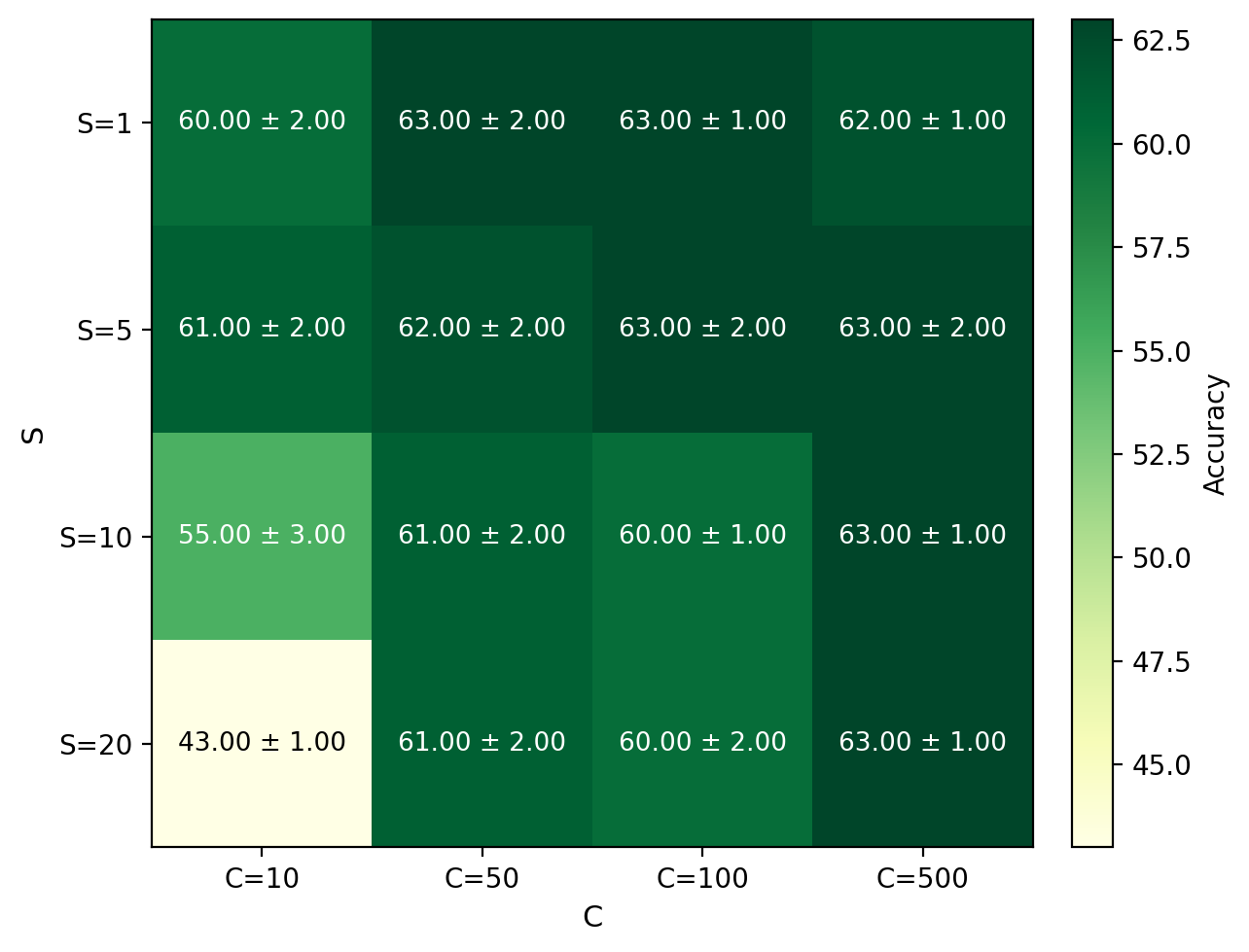}
    \caption{Accuracy.}
    \label{fig:acc_heatmap}
\end{subfigure}
\hfill
\begin{subfigure}[b]{0.48\textwidth}
    \centering
    \includegraphics[width=\linewidth]{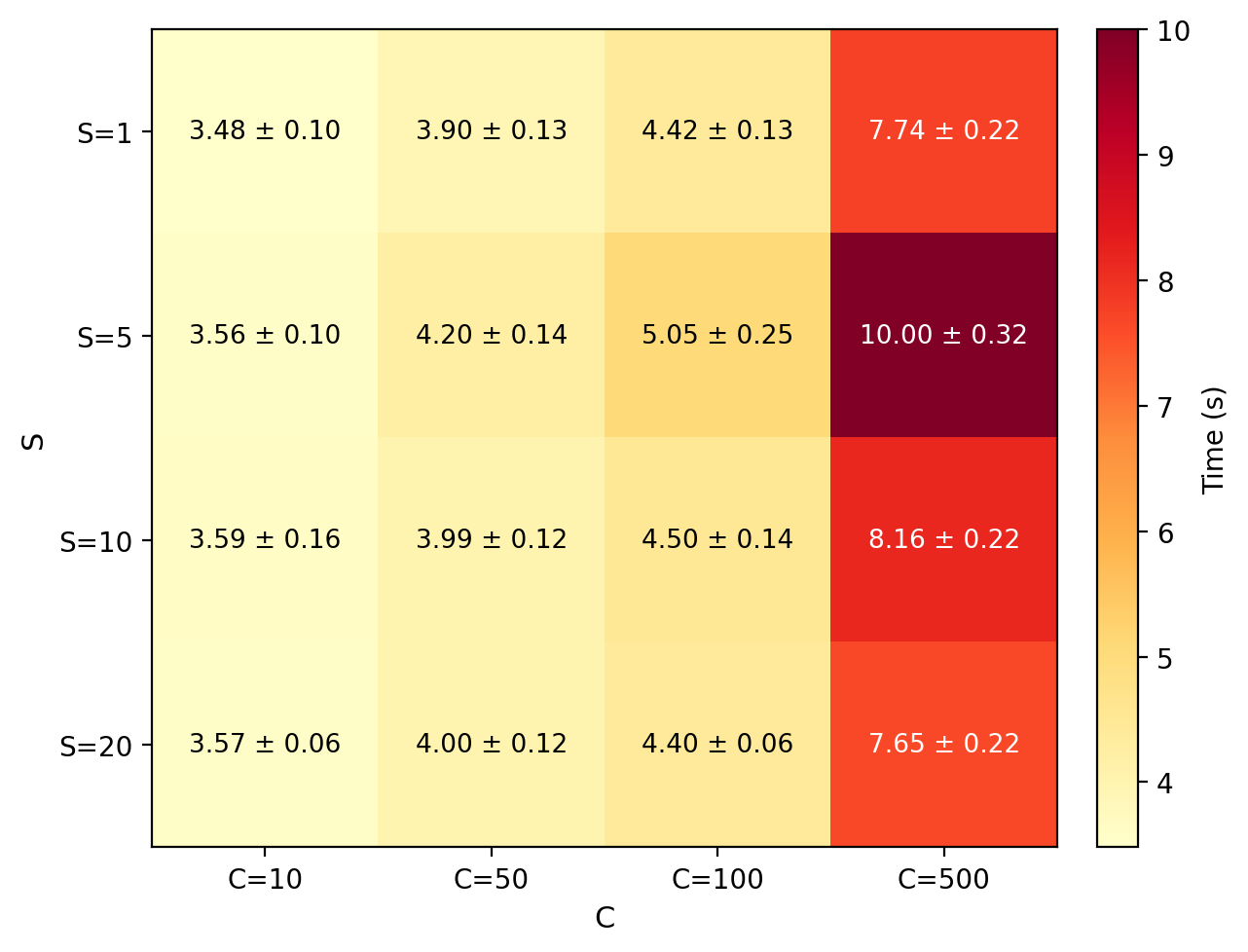}
    \caption{Training time.}
    \label{fig:time_heatmap}
\end{subfigure}
\caption{Grid search over clause count $C$ and specificity $S$ on CombMoisture at fixed $T=1000$, reporting (a) Accuracy and (b) Training time (mean $\pm$ std over seeds).}
\label{fig:hyperparameter_tuning}
\end{figure*}

\paragraph{Bayesian and Tabular.}
For the Bayesian datasets as well as the openml tabular datasets (HIGGS, ELECTRICITY, MAGIC, and PHISHING), preliminary hyperparameter selection was conducted using the \textit{CombMoisture} target node from the Hailfinder network. Combinations of $C$, $T$, and $S$ were evaluated in terms of accuracy and training time, as illustrated in Fig.~\ref{fig:acc_heatmap} and Fig.~\ref{fig:time_heatmap}. The parameter $T$ was fixed at $1000$ throughout the evaluation, and $S = 1.0$ was selected due to its consistently strong accuracy and computational efficiency. Although $C = 50$ produced competitive performance, $C = 100$ was ultimately chosen because it yielded marginally higher and more stable accuracy across repeated runs while remaining computationally practical. Consequently, the configuration $(C = 100,\; T = 1000,\; S = 1.0)$ was adopted for both the Bayesian and openml tabular datasets and applied uniformly across all datasets without performing additional hyperparameter tuning for each individual dataset.

\begin{figure*}[htbp]
\centering
\begin{subfigure}[b]{0.48\textwidth}
    \centering
    \includegraphics[width=1.0\linewidth]{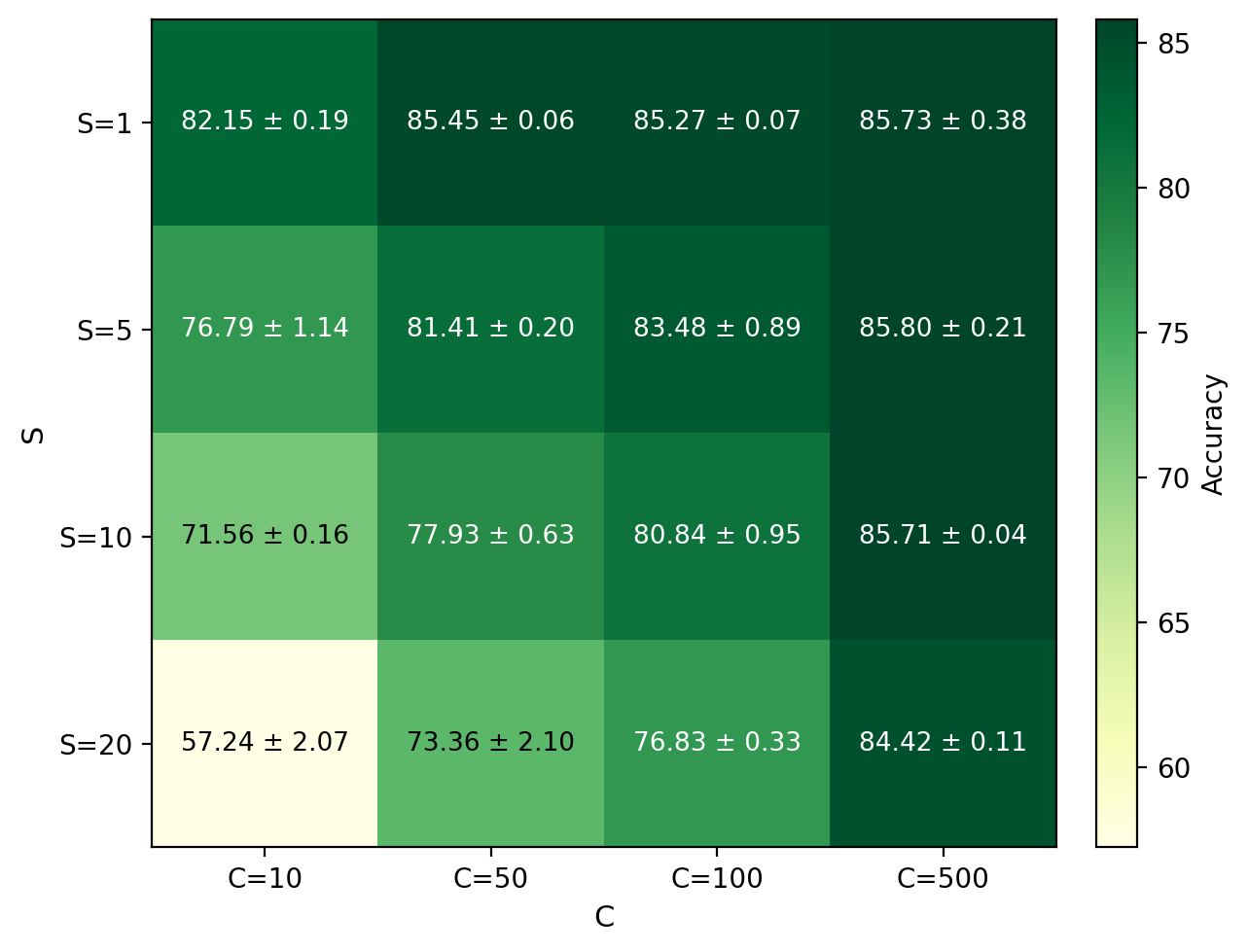}
    \caption{Accuracy.}
    \label{fig:text_tuning_acc}
\end{subfigure}
\hfill
\begin{subfigure}[b]{0.48\textwidth}
    \centering
    \includegraphics[width=1.0\linewidth]{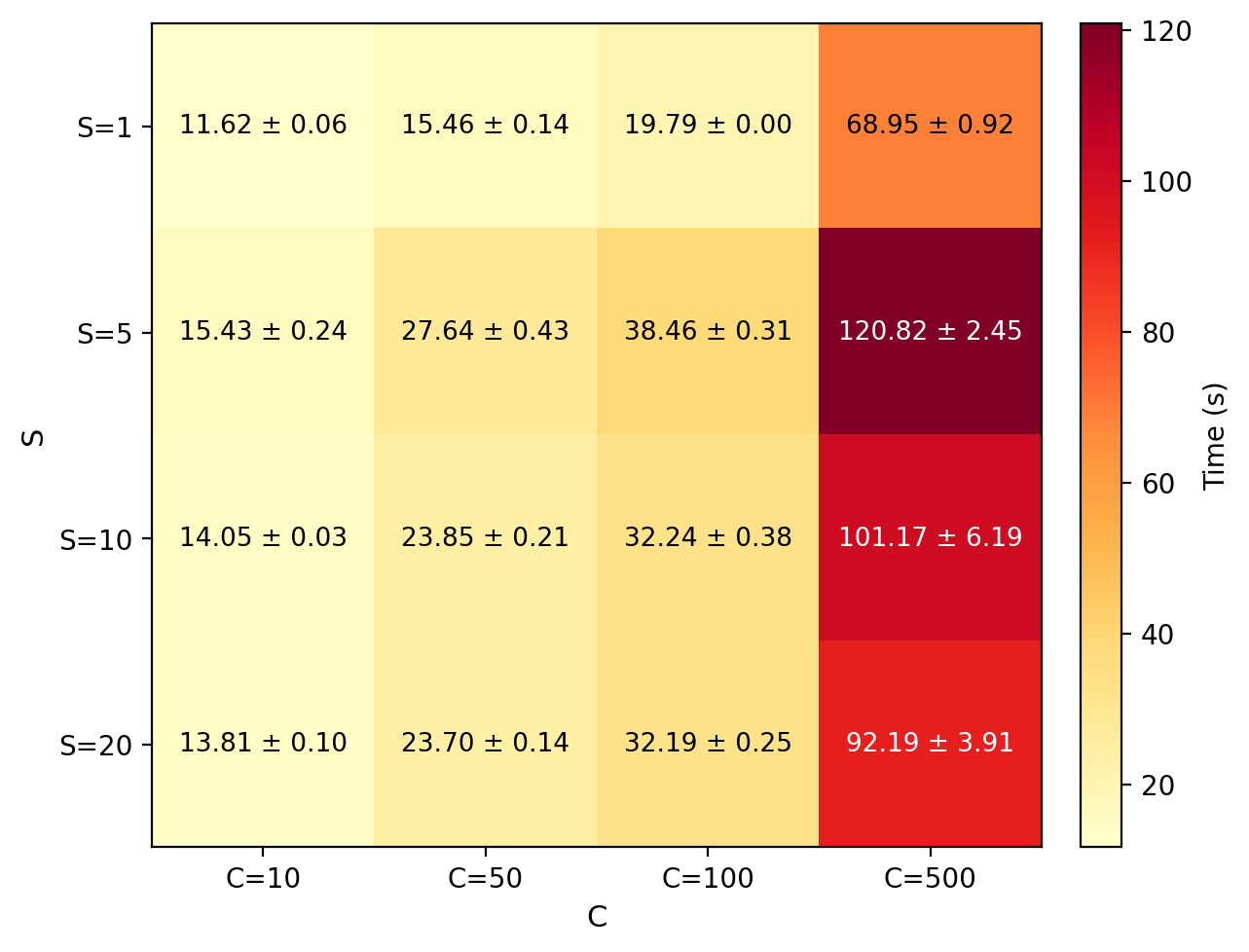}
    \caption{Training time.}
    \label{fig:text_tuning_time_}
\end{subfigure}
\caption{Grid search over clause count $C$ and specificity $S$ on REUTERS at fixed $T=1000$, reporting (a) Accuracy and (b) Training time (mean $\pm$ std over seeds).}
\label{fig:text_tuning}
\end{figure*}

\paragraph{Text.}
$S=1$ was again selected, in as much as accuracy consistently degraded with increasing specificity, while the training time increased sharply, as depicted in Figure~\ref{fig:text_tuning}. Among the clause counts, $C=100$ and $C=500$ offered marginal accuracy gains over $C=50$ (85.27--85.73\% vs.\ 85.45\%), but at 1.3--3.5$\times$
× the training time. Given this negligible accuracy trade-off, $C=50$ was adopted on account of its substantially lower computational cost, thereby giving a final configuration of $C=50$, $T=1000$, $S=1$ for the text data.

\paragraph{Image.}
A larger fixed configuration, $C=1000$, $T=5000$, $S=10$, is used for MNIST, FMNIST, and KMNIST, reflecting the higher dimensionality of pixel-based input relative to tabular, Bayesian, and text features.

\end{document}